\documentclass[11pt,letterpaper]{article}
\usepackage[T1]{fontenc}
\usepackage{lmodern}
\usepackage[scaled=.90]{helvet}

\usepackage{amsmath,amssymb}
\usepackage{graphicx,xcolor,booktabs,array}
\usepackage[letterpaper,left=1in,right=1in,top=1.04in,bottom=1.03in,headheight=14pt,headsep=13pt,footskip=24pt]{geometry}
\usepackage{hyperref}
\definecolor{ink}{HTML}{152E44}
\definecolor{teal}{HTML}{006B65}
\definecolor{muted}{HTML}{465E72}
\definecolor{hair}{HTML}{B3C6CE}
\hypersetup{pdftitle={CareDrive-V2: Single-Trajectory Refinement Across Driving Planners},
pdfauthor={Xiao Ma, Yijun Chen, Zhiquan Hu, Jicheng Zhao, Lin Zhang, Ran Ji, Jie Huang, Changwang Zhang, Chuang Dai},
pdfsubject={Trajectory refinement for autonomous driving on NAVSIM v1},
pdfkeywords={autonomous driving, trajectory refinement, motion planning, NAVSIM},
colorlinks=true,linkcolor=teal,citecolor=teal,urlcolor=teal,pdfdisplaydoctitle=true}
\makeatletter
\newcommand{\runhead}[2]{\vbox{\hbox to \textwidth{\sffamily\fontsize{8.8}{10}\selectfont
  \textcolor{teal}{\bfseries #1}\hfil\textcolor{muted}{#2}}\vskip4.5pt\textcolor{hair}{\hrule height .5pt}}}
\def\ps@report{%
  \def\@oddhead{\runhead{CareDrive-V2}{Single-trajectory refinement for autonomous driving}}%
  \def\@oddfoot{\hfil{\sffamily\small\color{muted}\thepage}\hfil}%
  \let\@evenhead\@oddhead\let\@evenfoot\@oddfoot}
\def\ps@opening{\ps@report\def\@oddhead{\runhead{TECHNICAL REPORT}{17 December 2026}}}
\renewcommand\section{\@startsection{section}{1}{\z@}{-9pt plus -1pt minus -1pt}{3pt}
  {\normalfont\fontsize{15.5}{17.6}\selectfont\bfseries\color{ink}}}
\renewcommand\subsection{\@startsection{subsection}{2}{\z@}{-6.8pt plus -.8pt minus -.5pt}{1.8pt}
  {\normalfont\fontsize{12.3}{14.2}\selectfont\bfseries\color{ink}}}
\renewcommand{\@seccntformat}[1]{\textcolor{teal}{\csname the#1\endcsname}\hspace{.68em}}
\makeatother
\newcommand{\lead}[1]{\textcolor{ink}{\textbf{#1}}\enspace}
\newcommand{\gain}[1]{\textcolor{teal}{\textbf{#1}}}
\newcommand{\nt}{\textsc{Navtest}}
\newcommand{\arcite}[1]{\href{https://arxiv.org/abs/#1}{arXiv:#1}}
\newcommand{\paperTitle}{CareDrive-V2}
\begin{document}
\thispagestyle{opening}
\begin{center}
{\fontsize{25}{27}\selectfont\bfseries\color{ink}\paperTitle\par}
\vspace{1pt}
{\fontsize{18.5}{21}\selectfont\bfseries\color{ink}Single-Trajectory Refinement Across Driving Planners\par}
\vspace{5pt}
{\normalsize
Xiao Ma$^{\dagger}$\quad Yijun Chen$^{\dagger}$\quad Zhiquan Hu\quad Jicheng Zhao\quad Lin Zhang\\[1pt]
Ran Ji\quad Jie Huang\quad Changwang Zhang\quad Chuang Dai\par}
{\small\itshape\color{muted}$^{\dagger}$\,Xiao Ma and Yijun Chen contributed equally and share first authorship.\par}
\end{center}
\vspace{-10pt}
\begin{abstract}
\hyphenpenalty=2500\relax
Building on CARE-Drive v1, we introduce \textbf{CareDrive-V2}, a new refinement strategy that lets a single set of experts improve trajectories from different driving planners.
The experts start from the planner's chosen trajectory and iteratively refine its waypoints and headings.
In each round, they compare candidate corrections with the original plan and select an update based on predicted progress and risk.
With the same weights and decision rule, CareDrive-V2 improves all nine planners on both evaluation splits, including one planner held out throughout development.
Gains average \textbf{+2.35 PDMS points} on NAVTEST and \textbf{+1.21 points} on the confirmation split.
CareDrive-V2 achieved \textbf{97.278 PDMS} on NAVSIM v1, ranking \textbf{third} on the public leaderboard in December 2026.
\end{abstract}
\section{Introduction}
The geometry of a turn and the speed at which a vehicle takes it are closely linked. A planner can choose a plausible path yet brake early enough to leave much of the turn unfinished. Simply moving its endpoint forward risks cutting across the bend. A useful correction must account for how the vehicle will execute the entire plan.

The trajectory passed to the controller gives us a common interface across driving systems. CareDrive-V2 uses recent observations to generate and rank alternatives around that trajectory. The same experts refine outputs from both proposal-ranking systems and vision-language-action models.

\lead{Inference-time scaling.}One planner call supports multiple rounds of refinement. Each additional round reuses the encoded scene and searches around the previous winner. In Figure~\ref{fig:turn}, the first round changes the turn geometry and later rounds adjust the timing.

\begin{minipage}{\linewidth}
\centering
\includegraphics[width=.996\linewidth]{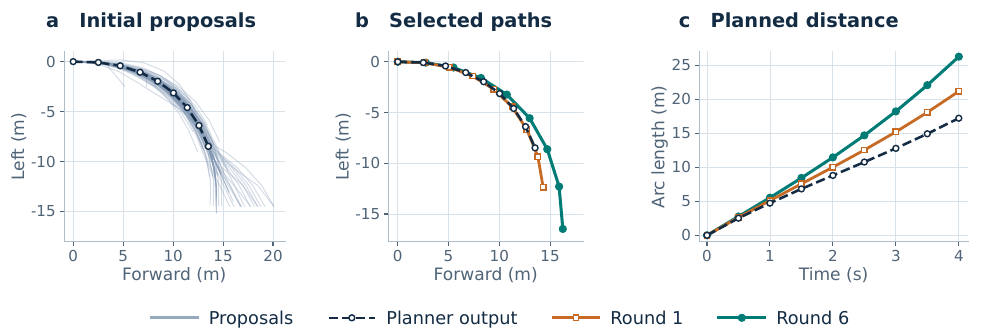}
\refstepcounter{figure}\label{fig:turn}
\par\smallskip
\raggedright\small\lead{Figure \thefigure.\enspace Refining a right turn in \nt.}%
The refiner generates alternatives around one input (a) and selects a path after each round (b). Markers are 0.5\,s apart. In this example, planned travel over four seconds increases from 17.2 to 21.2 to 26.3\,m (c). Each curve connects the eight commanded poses to the current ego position.
\end{minipage}
\newpage
\section{Refinement from a single plan}
CARE-Drive~\cite{care} separates waypoint correction from heading generation and conditions the experts on a planner's predictive features. Other planners learn to score alternatives~\cite{clover,sta}, and TOAD~\cite{toad} initializes test-time search from a planner's proposals. CareDrive-V2 starts from the trajectory that survives the planner's selection step. A separate scoring model learns to compare edits to that trajectory, using the same observation and motion features for each planner.

\subsection{What the refiner observes}
The input plan $p=(p_t)_{t=1}^{8}$ contains positions $r_t=(x_t,y_t)$ in meters and headings $\psi_t$ in radians, sampled every 0.5\,s in the current ego frame. The output has the same shape and timing. The ego state contains four recent poses, current velocity and acceleration in two axes, and a four-way navigation command. These inputs and the sensor history form a common interface for all nine planners.

At times $-1.5,-1.0,-0.5$ and $0$\,s, we align LiDAR sweeps to the current pose and rasterize them at 0.5\,m resolution. Each sweep contributes two height-binned point counts, maximum height, and intensity to a $16\times160\times128$ tensor. A separate frozen visual encoder~\cite{fpd} processes the front, front-left, and front-right views at each time. It produces 48 feature vectors of dimension 256 per time step. The refiner encodes each scene once and reuses the resulting features in every round. Trajectory queries attend to image features through four attention heads.

\subsection{Generating alternatives}
We vary progress along the path, lateral offset, and heading. For example, a local edit to a reference pose uses the local forward and lateral unit vectors $e_t=(\cos\psi_t,\sin\psi_t)$ and $n_t=(-\sin\psi_t,\cos\psi_t)$,
\begin{equation}
    r'_t = r_t + a_t e_t + b_t n_t,\qquad \psi'_t = \psi_t + h_t .
    \label{eq:edit}
\end{equation}
Here $a_t$, $b_t$, and $h_t$ are longitudinal, lateral, and angular changes. On a bend, a forward translation can cut across the turn. We therefore also resample the path at perturbed arc lengths. Smooth time profiles let the vehicle make progress early and slow down near the endpoint. Other candidates pair a lateral displacement with a heading change derived from its rate along the path.

The first round evaluates 171 candidates, including the original. The second round scales the winning edit, varies its timing, mixes high-ranked alternatives, and retains runners-up. Rounds three through six progressively reduce the perturbation scale around the current winner, using factors of 0.66, 0.46, 0.32, and 0.22. Every later round compares 144 candidates, including the unmodified input and the previous winner. With one planner output and a single scene encoding, $K$ rounds require $171+144(K-1)$ candidate evaluations, or 891 for six rounds, counting repeats.

\subsection{From commanded poses to vehicle motion}
Identical waypoint offsets can have different effects at different speeds. For each proposal we interpolate the poses at 0.1\,s intervals and simulate a tracking controller with a kinematic bicycle model. We sample its predicted position, heading, and speed at the eight plan times. Every alternative starts from the measured velocity and acceleration. The discrepancy between a commanded pose and its tracked counterpart provides a direct cue to the ranker. For example, a sharp lateral edit may place a commanded waypoint inside the lane even as the tracked front corner approaches the boundary.
\newpage
\section{Learning when to change the plan}
\subsection{Estimating gain and risk}
One set of networks predicts losses for individual driving metrics from scene features, motion, and the candidate path. A second set examines the vehicle footprint. For each predicted pose $(\tilde r_t,\tilde\psi_t)$ with speed $v_t$, it samples the LiDAR feature map at 12 locations of the form
\begin{equation}
    z_{tj}=\tilde r_t + (d_j+\tau_j v_t)\,\tilde e_t + b_j\,\tilde n_t .
    \label{eq:exposure}
\end{equation}
The unit vectors $\tilde e_t$ and $\tilde n_t$ follow the tracked heading. Fixed offsets $(d_j,b_j)$ cover the body and front corners. Positive look-ahead times $\tau_j$ extend the queries forward by up to 1.3\,s of travel. A faster approach therefore changes which parts of the scene the model examines, even at the same pose.

We combine predictions, disagreement across networks, and motion features in two groups of residual multilayer perceptrons. The first group uses 12 decision heads to rank edits from trajectory and scene predictions. The second uses 16 heads and incorporates the footprint features. For a proposed path $q$, let $s(q)$ be its normalized training score, $g(q)=s(q)-s(p)$ its paired gain, and $g_-(q)=\max\{-g(q),0\}$. The heads learn to predict both the component losses and the consequences of changing $p$, including $g_-$ and the event that an edit reduces a positive score to zero.

\subsection{Training and selection}
We obtain supervision by scoring each proposal separately against the benchmark reference. Offline labels capture progress, compliance, comfort, and collision risk along the simulated motion. Alongside pointwise prediction and pairwise ranking losses, we minimize a listwise regret term. For candidate set $\mathcal C$, temperature $T$, and learned training utility $u$, this term is
\begin{equation}
 \mathcal L_{\rm regret} =
 \sum_{q\in\mathcal C}
 \frac{\exp(u(q)/T)}{\sum_{v\in\mathcal C}\exp(u(v)/T)}
 \left[\max_{v\in\mathcal C}s(v)-s(q)\right].
 \label{eq:regret}
\end{equation}
The loss assigns each candidate a cost equal to its score gap from the best member of the set. An additional penalty emphasizes severe losses. We fit the final decision heads for 30 epochs using AdamW, an effective batch of 2,048, and base learning rates of 0.0023 and 0.0021 for the two groups. We apply a short warm-up followed by cosine decay.

At inference, each group averages its logits before converting them into predicted losses. Let $E$, $R$, $P$, and $D$ denote predicted total loss, a weighted combination of collision, road, time-to-collision and comfort losses, a weighted progress deficit, and expected downside $g_-$, respectively. Write $\delta X=X(p)-X(q)$ within each group. We use
\begin{equation}
 U_k(q)=\alpha_k\delta E+\beta_k\delta R+\gamma_k\delta P+4\delta D,\qquad
 q^\star=\arg\max_{q\in\mathcal C}\tfrac12\big[U_1(q)+U_2(q)\big].
 \label{eq:select}
\end{equation}
The weights $(\alpha_k,\beta_k,\gamma_k)$ for the two groups are $(0.5,0.5,1.0)$ and $(0.8,0.2,0.2)$. Here $R$ adds collision and drivable-area losses to time-to-collision and comfort losses weighted by $5/12$ and $2/12$. The progress term $P$ weights the predicted progress deficit on positive-score outcomes by $5/12$. The original plan has zero relative utility by construction and wins ties. Each round compares every candidate to that same plan, so a later round can reverse an earlier edit.
\newpage
\section{Experiments}
\subsection{Paired evaluation on NAVSIM v1}
NAVSIM~\cite{navsim} evaluates a submitted plan by simulating the ego vehicle against logged traffic. We use the Predictive Driver Model Score (PDMS) and pair every refined trajectory with the exact planner output that seeded it. For planner $m$ and a split of $N$ scenes, the gain in PDMS points is
\begin{equation}
 \Delta_m=\frac{100}{N}\sum_{i=1}^{N}
 \bigl[s_i(q^\star_{im})-s_i(p_{im})\bigr],
\end{equation}
where $s_i$ is the normalized evaluator score in scene $i$. The macro-average gives each planner equal weight. The official ranking comes from the December 2026 public leaderboard~\cite{board}.

\lead{Data and model selection.}We partition driving logs into five disjoint sets. We train the prediction networks on 52,829 scenes, fit the decision heads on 13,329 calibration scenes, and select the refinement rule on 13,189 development scenes. Eight of the nine planners in Table~\ref{tab:gains} contribute trajectories to these stages. We reserve DriveSTA-Scale for transfer evaluation. We freeze the rule before scoring the two evaluation sets used in our earlier experiments, \nt{} and a confirmation split drawn from separate \textsc{Navtrain} logs.

\lead{Uncertainty.}We resample whole driving logs with replacement 10,000 times within each split. The bootstrap keeps all planners and all versions of each trajectory together, preserving correlations between nearby scenes. We compute scene-weighted gains in each draw and report the 2.5th and 97.5th percentiles.

\medskip
\begin{minipage}{\linewidth}
\refstepcounter{table}\label{tab:gains}
{\small\lead{Table \thetable.\enspace Inference-time scaling across nine planners.}%
Each planner runs once per scene. The \mbox{\textbf{6 vs.\ 1}} columns give the additional PDMS points from five more rounds, calculated before rounding. Other gains use the original plan as the baseline. Paired 95\% intervals cover six-round gains over 136 logs per split.}\par\vspace{4pt}
\centering
\small
\setlength{\tabcolsep}{2.8pt}\renewcommand{\arraystretch}{1.14}
\begin{tabular*}{\linewidth}{@{\extracolsep{\fill}}lrrrcrrrc@{}}
\toprule
&\multicolumn{4}{c}{\textbf{\nt{} \enspace(12,146 scenes)}}&\multicolumn{4}{c}{\textbf{Confirmation \enspace(9,171 scenes)}}\\
\cmidrule(lr){2-5}\cmidrule(l){6-9}
\textbf{Planner} & 1 round & 6 rounds & \gain{6 vs.\ 1} & 95\% CI & 1 round & 6 rounds & \gain{6 vs.\ 1} & 95\% CI\\
\midrule
ChainFlow-VLA~\cite{chain} & +2.15 & +2.31 & \gain{+0.17} & [1.93, 2.71] & +0.94 & +1.09 & \gain{+0.15} & [0.92, 1.24] \\
CLOVER~\cite{clover} & +1.79 & +2.11 & \gain{+0.32} & [1.79, 2.46] & +0.48 & +0.61 & \gain{+0.14} & [0.49, 0.74] \\
DriveSTA-Base~\cite{sta} & +1.69 & +1.87 & \gain{+0.19} & [1.49, 2.26] & +0.70 & +0.78 & \gain{+0.08} & [0.58, 0.99] \\
DriveSTA-Scale$^{\dagger}$~\cite{sta} & +1.39 & +1.64 & \gain{+0.26} & [1.28, 2.02] & +0.56 & +0.66 & \gain{+0.10} & [0.51, 0.83] \\
DrivoR~\cite{drivor} & +1.81 & +2.08 & \gain{+0.27} & [1.72, 2.43] & +1.11 & +1.25 & \gain{+0.13} & [1.07, 1.42] \\
FPD-Drive~\cite{fpd} & +1.82 & +2.02 & \gain{+0.20} & [1.66, 2.40] & +0.95 & +1.07 & \gain{+0.12} & [0.92, 1.21] \\
FPD-Drive-Pro~\cite{fpd} & +1.17 & +1.40 & \gain{+0.23} & [1.11, 1.66] & +0.89 & +0.93 & \gain{+0.05} & [0.78, 1.06] \\
Qwen-Drive~\cite{qwen} & +5.34 & +5.77 & \gain{+0.44} & [4.95, 6.66] & +3.29 & +3.57 & \gain{+0.28} & [3.17, 4.03] \\
TOAD~\cite{toad} & +1.61 & +1.94 & \gain{+0.33} & [1.60, 2.31] & +0.84 & +0.94 & \gain{+0.10} & [0.79, 1.08] \\
\midrule
\textbf{Macro-average} & +2.08 & +2.35 & \gain{+0.27} & [2.03, 2.67] & +1.08 & +1.21 & \gain{+0.13} & [1.09, 1.33] \\
\bottomrule
\end{tabular*}
\par\raggedright\footnotesize $^{\dagger}$\,We withhold this planner's outputs throughout training, calibration, and development.
\end{minipage}

\subsection{Transfer across planners}
The shared refiner improves all nine planners on both splits (Table~\ref{tab:gains}). On \nt{}, gains range from +1.40 to +5.77 points. Qwen-Drive sees the largest gain, and the other eight planners average +1.92 points. The held-out DriveSTA-Scale gains +1.64 on \nt{} and +0.66 on the confirmation split.
\newpage
\section{Inference-Time Scaling}
\lead{One planner call, two search budgets.}Each base planner runs once per scene. We keep all model weights, sensor inputs, and the ranking rule fixed. Only the number of refinement rounds changes. We compare the first-round output (171 candidate evaluations) with the sixth-round output (891 evaluations) for the same initial plan.

\lead{Consistent gains across planners.}Six rounds outperform one for all nine planners on both splits (Table~\ref{tab:gains}). The extra rounds add 0.17 to 0.44 PDMS points per planner on \nt{} and 0.05 to 0.28 on the confirmation split. The mean increases are \textbf{+0.27} points (paired 95\% CI $[0.19,0.34]$) and \textbf{+0.13} points ($[0.10,0.16]$), respectively. For the held-out DriveSTA-Scale, the gains are +0.26 and +0.10 points.

\lead{Timing through a turn.}Figure~\ref{fig:turn} shows a right turn from the held-out planner. The first round changes the terminal heading by $16.6^\circ$ and extends the planned path by 4.0\,m. Five more rounds add 5.1\,m while changing the terminal heading by just $0.2^\circ$. After the first round selects the turn geometry, the later rounds adjust how far the vehicle travels within the same horizon.

\lead{Computation.}We time individual requests on one Ascend 910C after four warm-up calls, with three earlier image feature sets cached. Across 100 calls, median processing time is 252\,ms for one round and 641\,ms for six. These measurements cover LiDAR processing, encoding the current camera views, and all refinement steps. The first round captures 89\% of the six-round mean gain on \nt.

\section{Conclusion}
CareDrive-V2 uses a single trajectory as the interface between a driving planner and a shared set of refinement experts. With all weights fixed, extending refinement from one to six rounds improves every evaluated planner on both splits. The refiner absorbs all additional computation while the planner runs once.

\smallskip
{\small\textit{Writing tools.} OpenAI Codex assisted with drafting, plotting, and checking the reported gains against archived results.\par}
\end{document}